\documentclass[10pt,twocolumn,letterpaper]{article}

\usepackage{cvpr}              
\definecolor{cvprblue}{rgb}{0.21,0.49,0.74}
\usepackage[pagebackref,breaklinks,colorlinks,allcolors=cvprblue]{hyperref}

\def\confName{CVPR}
\def\confYear{2027}

\title{From Critique to Credit: Grounding VLM Feedback for Image Editing}

\author{
  Jicai Pan \quad Yingguo Gao \quad Bingcan Wang \quad
  Jingting Ding \quad Jinjie Gu\\
  Ant Group\\
  {\small\texttt{panjicai.pjc@antgroup.com}}
}
\begin{document}
\maketitle
\begin{abstract}
While reinforcement learning (RL) is increasingly applied to post-train image editing models, fine-grained spatial credit assignment remains challenging, as successful semantic edits and localized artifacts frequently coexist in a single output. Prior methods either apply credit over rigid, predefined regions without localizing actual defects, or depend on specialized spatial reward models trained with costly dense annotations. Instead, we observe that vision-language model (VLM) judges already encode rich spatial cues aligned with their textual critiques. Motivated by this insight, we propose Critique-to-Credit (C2C), a framework that grounds VLM textual critiques into dense spatial credit for RL-based image editing. Specifically, C2C extracts attention maps of defect-describing tokens over the source and edited images, filters out noisy activations, and aggregates them into refined defect heatmaps. For underperforming samples, C2C uses these heatmaps to redistribute negative credit toward defect-associated regions while mitigating over-suppression elsewhere through an auxiliary patch-level objective. C2C operates without ground-truth masks, region annotations, or auxiliary localization models. Qualitative visualizations show that the resulting maps highlight visual evidence matching the judge's diagnoses. Experiments on GEdit-Bench and ImgEdit-Bench with Qwen-Image-Edit-2511 and FLUX.2-klein-9B demonstrate gains over standard Flow-GRPO, with pairwise evaluations and visual comparisons further highlighting improvements in local detail preservation and edit completeness.

\end{abstract}

\section{Introduction}
\label{sec:intro}

Reinforcement learning (RL) has emerged as a promising paradigm for improving instruction adherence and human preference alignment in image editing~\cite{editgrpo,arro,cocoedit,rcgrpo}. However, optimizing editing models with image-level rewards suffers from coarse spatial credit assignment. Edited results are rarely uniformly successful or flawed; rather, desirable semantic modifications often coexist with incomplete transformations, localized artifacts, or unintended background changes within the same output canvas~\cite{editgrpo,spatialflowgrpo,spatialreward}. For flawed samples, a single scalar advantage distributes negative credit uniformly across the image without distinguishing defect-associated regions from properly edited areas. This indiscriminate penalty can suppress valid editing behaviors alongside actual defects. Resolving these localized failures therefore calls for fine-grained spatial credit assignment that concentrates penalties on defect-associated regions while reducing unnecessary suppression elsewhere.

To move beyond uniform reward signals, recent works have sought to introduce spatially resolved feedback. One line of work relies on heuristic region partitioning, assigning distinct rewards to predefined editing and preservation zones~\cite{editgrpo,cocoedit,rcgrpo}. While beneficial for background preservation, these masks reflect the intended scope of an edit rather than the specific defects that actually emerge. Consequently, they do not explicitly localize individual failures within either the editing or preservation region. Another line of research trains specialized spatial evaluators to produce dense regional scores or localized critiques~\cite{spatialflowgrpo,spatialreward,viescore2}. Despite offering explicit spatial cues, these methods require labor-intensive dense supervision and costly evaluator training, substantially complicating the optimization pipeline.

In this work, we observe that defect-specific spatial cues are already encoded within the VLM judge itself. When a VLM articulates critiques describing localized editing flaws, the internal attention activations of those defect-describing tokens naturally concentrate on the erroneous visual regions. This finding reveals that textual critiques and spatial grounding are tightly coupled: the VLM's linguistic critique acts as an intrinsic semantic probe, unlocking instance-specific spatial signals directly from the reward model.

Motivated by this insight, we propose \textbf{Critique-to-Credit (C2C)}, a lightweight framework that grounds textual critiques into dense spatial credit for RL-based image editing. Given a source image, an editing instruction, and the edited output, the VLM judge generates a diagnostic critique alongside an image-level quality score. \textbf{C2C} identifies key tokens describing specific defects, extracts their visual attention responses across both source and edited images, suppresses noisy background activations, and aggregates the signals into refined defect heatmaps. During policy optimization, these heatmaps guide an auxiliary patch-level objective for underperforming candidates, redistributing negative credit toward defect-associated regions while mitigating over-suppression elsewhere. Consequently, \textbf{C2C} delivers fine-grained, defect-aware spatial credit assignment without requiring region annotations, predefined editing masks, or auxiliary localization networks.

Our main contributions are summarized as follows:
\begin{itemize}
    \item We uncover that visual attention associated with a VLM judge's diagnostic critiques provides readily accessible spatial cues, offering an underexplored source of instance-specific feedback for fine-grained spatial credit assignment.

    \item We introduce \textbf{C2C}, a framework that refines defect-token attention into dense spatial heatmaps and redistributes negative credit for underperforming rollouts, enabling localized credit assignment without mask annotations or auxiliary networks.

    \item We validate \textbf{C2C} both qualitatively and quantitatively across two editing backbones on GEdit-Bench and ImgEdit-Bench, demonstrating that our defect maps align with the judge's visual diagnoses while achieving gains over standard Flow-GRPO.
\end{itemize}
\section{Related Work}
\label{sec:related_works}

\subsection{Reinforcement Learning for Diffusion and Flow Models}
Reinforcement learning is widely used to align diffusion and flow-matching models with human preferences and task goals. Early diffusion RL methods formulate denoising as a sequential decision process, where DDPO~\cite{ddpo} applies policy gradients and DPOK~\cite{dpok} introduces a KL-regularized objective for reward-driven fine-tuning, while AlignProp~\cite{alignprop} and DRaFT~\cite{draft} backpropagate differentiable rewards directly through generation. More recently, Flow-GRPO~\cite{flowgrpo} enables online Group Relative
Policy Optimization (GRPO)~\cite{deepseekmath} for flow matching via stochastic sampling that preserves marginal distributions. DanceGRPO~\cite{dancegrpo} treats denoising as a stochastic policy and
uses GRPO to fine-tune diffusion and rectified flow models for image
and video generation. DiffusionNFT~\cite{diffusionnft} performs online reward optimization through the forward process without estimating reverse-trajectory likelihoods. However, standard image-level GRPO derives a single sample-level advantage from terminal rewards and applies it uniformly across the latent grid, offering limited guidance for localized updates.

\subsection{Spatial Credit Assignment for Visual Generation}

\paragraph{Text-to-Image Generation.}
Prior work uses spatial signals to assign local rewards, reweight advantages, or constrain updates. PXPO~\cite{pxpo} maps externally supplied pixel-level rewards onto the latent grid, and Focus-N-Fix~\cite{focusnfix} uses defect heatmaps or reward gradients to constrain changes outside problematic regions. ViPO~\cite{vipo}, STAR~\cite{star}, and SGA-Flow-GRPO~\cite{sgaflowgrpo} reweight a shared sample-level advantage across latent locations using pretrained visual features, generator text--image attention, and reward gradients, respectively. CAST~\cite{cast} scores verifiable prompt components separately and uses attention from a frozen VLM to map each component's advantage to the corresponding image regions. Other methods train spatial evaluators or detectors to obtain localized feedback. ImageDoctor~\cite{imagedoctor} predicts heatmaps of visual artifacts and text--image misalignment, then combines these heatmaps with image-level scores to compute spatially varying advantages. BoxFlow-GRPO~\cite{sdg} and D2G~\cite{d2g} convert detected defect boxes into local reward penalties for patch-level advantages. For visual text generation, SCANNER~\cite{scanner} employs a trained evaluator to localize and score text regions, assigning each target's advantage to its corresponding latent tokens.

\paragraph{Image Editing.}
Unlike text-to-image generation, image editing requires reference to the source image to judge both edit fulfillment and non-target preservation. Existing approaches largely rely on region masks or trained spatial evaluators to provide such localization. CoCoEdit~\cite{cocoedit} leverages edit masks to reward non-target preservation and encourage sufficient changes within the target region, while RC-GRPO-Editing~\cite{rcgrpo} uses edit masks to guide initial noise perturbations and rewards text--image attention inside the target zone. Edit-GRPO~\cite{editgrpo} segments edit targets in both source and edited images and assigns separate advantages to the resulting edit and preservation regions. SpatialReward~\cite{spatialreward} relies on predicted edit boxes to guide source--output comparison when computing an image-level reward. SpatialFlow-GRPO~\cite{spatialflowgrpo} trains a region-aware evaluator and maps advantages derived from its region-level rewards to the corresponding latent locations, whereas VIEScore2~\cite{viescore2} trains a spatially supervised image evaluator to predict image-level scores alongside a defect grid. Rather than relying on such predefined masks, external detectors, or extra evaluator training, \textbf{C2C} refines the scoring VLM's attention from defect-describing tokens to the source and edited images into spatial heatmaps, using them to concentrate negative credit on defective regions while mitigating over-suppression elsewhere.

\begin{figure*}[t]
    \centering
    \includegraphics[width=\textwidth]{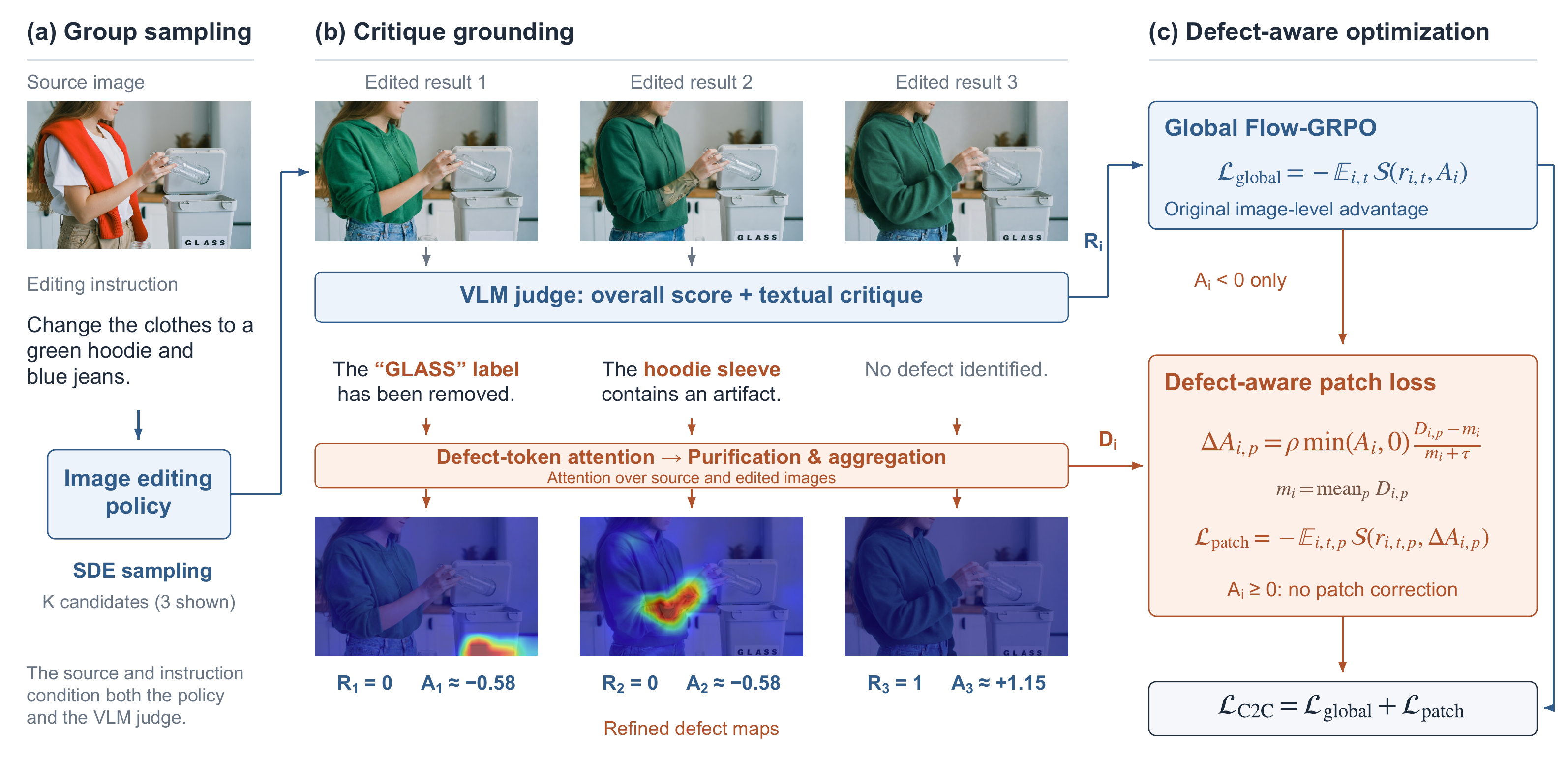}
    \caption{\textbf{Overview of Critique-to-Credit (C2C).}
    The three panels illustrate group sampling, critique grounding, and defect-aware spatial optimization.}
    \label{fig:c2c_overview}
\end{figure*}

\section{Method}
\label{sec:method}

Figure~\ref{fig:c2c_overview} illustrates the C2C framework. Given a source image $x$ and an editing instruction $c$, we sample a group of $K$ edited candidates $\{y_i\}_{i=1}^{K}$ from the rollout policy $\pi_{\mathrm{old}}$. An off-the-shelf VLM judge evaluates each candidate with an overall score and a diagnostic critique. While the scalar scores provide image-level rewards for Flow-GRPO~\cite{flowgrpo}, C2C grounds the textual critiques into spatial defect maps and introduces an auxiliary patch-level objective to redistribute negative credit across space.

\subsection{Grounding VLM Critiques into Defect Maps}
\label{sec:defect_grounding}

\paragraph{Structured VLM evaluation.}
For each candidate $y_i$, the VLM judge takes $(x,c,y_i)$ as input and is prompted to output a structured evaluation comprising an overall quality rating $R_i$ and a dedicated defect description field. The assessment jointly considers instruction fulfillment, preservation of non-target content, and visual quality. We treat $R_i$ as the image-level reward and collect all generated tokens within the defect description field as the defect-describing tokens $\mathcal{T}_i$ for spatial grounding.

To localize where reported failures occur, we extract self-attention weights from the defect tokens $\mathcal{T}_i$ to the visual tokens of both the source and edited images across the layers of the VLM's language backbone. At each layer, attention weights are averaged across heads and reshaped onto the corresponding image grids. Attention to the source image highlights the original content referenced in the critique, complementing the evidence from the edited image and helping localize incomplete edits and unintended changes.

\paragraph{Attention purification and aggregation.}
Raw attention maps often exhibit isolated activation spikes and vary in visual grounding strength across transformer layers depending on the prompt and failure mode. To obtain reliable spatial evidence, we first apply a local outlier filter $\mathcal{F}$ that replaces isolated activations lacking support in their $3 \times 3$ neighborhood with the local median. Then, for each defect token $u \in \mathcal{T}_i$ and each image branch $b \in \{\mathrm{src}, \mathrm{edit}\}$, we select the $k$ layers $\mathcal{L}_{i,u}^{b}$ with the largest total visual attention mass on that branch---identifying layers that actively attend to visual context---and average their filtered maps. Taking a patch-wise maximum across defect tokens yields a unified defect response for each branch:
\begin{equation}
\begin{aligned}
\overline H_{i,u}^{b}(p)
    &= \frac{1}{k}\sum_{\ell\in\mathcal{L}_{i,u}^{b}}
       \mathcal{F}\!\left(H_{i,u}^{b,\ell}\right)(p),\\
U_i^{b}(p)
    &= \max_{u\in\mathcal{T}_i}\overline H_{i,u}^{b}(p),
\end{aligned}
\label{eq:attention_aggregation}
\end{equation}
where $H_{i,u}^{b,\ell}$ denotes the head-averaged attention map for token $u$ at layer $\ell$.

We bilinearly resample $U_i^{\mathrm{src}}$ and $U_i^{\mathrm{edit}}$ onto a common spatial grid and combine them via summation. After smoothing with a $3 \times 3$ mean filter, we suppress weak background responses through thresholded linear rescaling into $[0,1]$ and resize the map to the flow model's latent patch grid $\Omega$, producing $D_{i,p} \in [0,1]$ for each spatial patch $p \in \Omega$. When the judge reports no defects, $D_{i,p}$ is set to zero everywhere.

\subsection{Defect-Aware Spatial Optimization with Flow-GRPO}
\label{sec:spatial_optimization}

\paragraph{Global image-level objective.}
From the image-level rewards, we compute the group-relative advantage:
\begin{equation}
\begin{aligned}
\overline R &= \frac{1}{K}\sum_{j=1}^{K}R_j,\\
A_i &= \frac{R_i-\overline R}{\sigma_R+\epsilon},
\end{aligned}
\label{eq:global_advantage}
\end{equation}
where $\sigma_R$ is the within-group reward standard deviation and $\epsilon > 0$ ensures numerical stability. A negative advantage ($A_i < 0$) indicates a candidate performing below the group average.

Following Flow-GRPO, we adopt the SDE formulation of the flow policy to compute Gaussian transition densities conditioned on $(x,c)$. At each optimized SDE step $t$, averaging element-wise transition log densities across channels and spatial patches $p \in \Omega$ yields global log densities $\ell_{\theta,i,t}$ and $\ell_{\mathrm{old},i,t}$ for the current and rollout policies, respectively. Defining the clipped surrogate as
\begin{equation}
\mathcal{S}_{\epsilon_{\mathrm{clip}}}(r,a)
    = \min\bigl\{ra,\operatorname{clip}_{\epsilon_{\mathrm{clip}}}(r)a\bigr\},
\label{eq:clipped_surrogate}
\end{equation}
where $\operatorname{clip}_{\epsilon_{\mathrm{clip}}}(r)$ bounds $r$ within $[1-\epsilon_{\mathrm{clip}},1+\epsilon_{\mathrm{clip}}]$, the global probability ratio and objective are given by
\begin{equation}
\begin{aligned}
r_{i,t}
    &= \exp\!\left(\ell_{\theta,i,t}-\ell_{\mathrm{old},i,t}\right),\\
\mathcal{L}_{\mathrm{global}}
    &= -\mathbb{E}_{i,t}
       \left[\mathcal{S}_{\epsilon_{\mathrm{clip}}}(r_{i,t},A_i)\right].
\end{aligned}
\label{eq:global_loss}
\end{equation}

\paragraph{Defect-aware advantage correction.}
To prevent uniform penalization of well-preserved regions in below-average rollouts, C2C concentrates negative credit on spatial patches with stronger defect evidence while mitigating suppression elsewhere. Let $m_i$ denote the spatial mean of the defect map. We define the zero-mean patch-level correction as
\begin{equation}
\begin{aligned}
m_i &= \frac{1}{|\Omega|}\sum_{p\in\Omega}D_{i,p},\\
\Delta A_{i,p}
    &= \rho\,\min(A_i,0)\,
       \frac{D_{i,p}-m_i}{m_i+\tau},
\end{aligned}
\label{eq:patch_correction}
\end{equation}
where $\rho \geq 0$ controls the redistribution strength and $\tau > 0$ stabilizes normalization when $m_i$ is small. For $A_i < 0$, patches with $D_{i,p} > m_i$ receive additional negative credit, whereas patches with $D_{i,p} < m_i$ receive positive offsets that counteract excessive global penalty. Because $\sum_{p\in\Omega}\Delta A_{i,p}=0$, the correction preserves the overall sample-level advantage $A_i$, and vanishes identically when $A_i \geq 0$. In practice, $\rho$ can also be scheduled across training stages to balance global alignment and local refinement.

\paragraph{Additive patch objective.}
To apply these spatial corrections locally, we average transition log densities over channels within each spatial patch $p \in \Omega$ without spatial pooling, obtaining patch-level log densities $\ell_{\theta,i,t,p}$ and $\ell_{\mathrm{old},i,t,p}$. Using the same sampled transitions and clipping range, the auxiliary patch-level loss is formulated as
\begin{equation}
\begin{aligned}
r_{i,t,p}
    &= \exp\!\left(\ell_{\theta,i,t,p}
                   -\ell_{\mathrm{old},i,t,p}\right),\\
\mathcal{L}_{\mathrm{patch}}
    &= -\mathbb{E}_{i,t,p}\!\left[
       \mathcal{S}_{\epsilon_{\mathrm{clip}}}(r_{i,t,p},\Delta A_{i,p})
       \right].
\end{aligned}
\label{eq:patch_loss}
\end{equation}
Rewards, defect maps, and advantage corrections are computed once per rollout and held fixed across all optimized SDE steps during policy updates. We combine the global and patch objectives with separate clipping:
\begin{equation}
\mathcal{L}_{\mathrm{C2C}}
    = \mathcal{L}_{\mathrm{global}}
    + \mathcal{L}_{\mathrm{patch}}.
\label{eq:c2c_loss}
\end{equation}
Decoupling the two surrogates preserves the standard image-level Flow-GRPO update driven by whole-image scores while allowing $\mathcal{L}_{\mathrm{patch}}$ to refine the spatial allocation of negative credit. When $\rho=0$ or $D_{i,p}$ is spatially uniform, $\mathcal{L}_{\mathrm{patch}}$ vanishes and C2C reduces exactly to Flow-GRPO. 
\section{Experiments}
\label{sec:exp}

\subsection{Experimental Setup}

\paragraph{Models and evaluation.}
We evaluate C2C using Qwen-Image-Edit-2511~\cite{qwenimageedit2511} and
the base checkpoint of FLUX.2-klein-9B~\cite{flux2klein9b}.
For RL training, we randomly sample 10,000 examples with English
instructions from EditScore-RL-Data~\cite{editscore}.
Qwen3.6-27B~\cite{qwen36} serves as the VLM reward judge, providing
an overall quality score and a textual critique for each editing result.
For each backbone, we compare the pretrained editor, standard
Flow-GRPO~\cite{flowgrpo}, and C2C.
We evaluate on ImgEdit-Bench~\cite{imgeditbench} and the English (EN)
and Chinese (CN) subsets of GEdit-Bench~\cite{geditbench}.

\begin{table*}[t]
    \centering
    \caption{Category-level and overall scores on ImgEdit-Bench. We evaluate all models using the official benchmark protocol. Higher is better for all metrics. Bold indicates the unique best result within each backbone group.}
    \label{tab:imgedit_main}
    \small
    \setlength{\tabcolsep}{4pt}
    \renewcommand{\arraystretch}{1.12}
    \resizebox{\textwidth}{!}{%
    \begin{tabular}{l*{10}{c}}
        \toprule
        Model / Method & Action & Add & Adjust & Background & Hybrid
        & Extract & Remove & Replace & Style & Overall \\
        \midrule
GPT-Image-2~\cite{gptimage2} & 4.88 & 4.65 & 4.72 & 4.56 & 4.14 & 4.17 & 4.58 & 4.82 & 4.98 & 4.63 \\
Nano-Banana-2~\cite{nanobanana2} & 4.24 & 4.47 & 4.48 & 4.32 & 3.85 & 3.82 & 4.67 & 4.40 & 4.95 & 4.40 \\
Qwen-Image-2.1~\cite{qwenimage21} & 4.29 & 4.47 & 4.39 & 4.24 & 3.62 & 3.27 & 4.25 & 4.63 & 4.95 & 4.26 \\
HunyuanImage-3.0-Instruct~\cite{hunyuanimage30instruct} & 4.50 & 4.50 & 4.58 & 4.32 & 3.55 & 3.09 & 4.62 & 4.65 & 4.95 & 4.33 \\
\midrule
\multicolumn{11}{l}{\textit{FLUX.2-klein-9B}} \\
\quad Base & \textbf{4.80} & 4.36 & 4.22 & 4.18 & 3.26 & 2.10 & 3.86 & 4.48 & \textbf{4.91} & 3.98 \\
\quad + Flow-GRPO & 4.79 & 4.36 & \textbf{4.28} & 4.22 & \textbf{3.38} & 2.08 & 4.12 & 4.47 & 4.86 & 4.01 \\
\quad + C2C (ours) & 4.77 & 4.36 & 4.24 & \textbf{4.24} & 3.20 & \textbf{2.11} & \textbf{4.44} & \textbf{4.59} & 4.77 & \textbf{4.05} \\
\midrule
\multicolumn{11}{l}{\textit{Qwen-Image-Edit-2511}} \\
\quad Base & \textbf{4.69} & 4.37 & 4.36 & \textbf{4.27} & 3.45 & 4.02 & 4.26 & 4.58 & 4.80 & 4.36 \\
\quad + Flow-GRPO & 4.56 & 4.42 & \textbf{4.45} & 4.04 & 3.55 & 4.07 & 4.36 & \textbf{4.60} & 4.80 & 4.37 \\
\quad + C2C (ours) & 4.55 & 4.42 & 4.42 & 4.13 & \textbf{3.61} & \textbf{4.11} & 4.36 & 4.55 & \textbf{4.82} & \textbf{4.38} \\
        \bottomrule
    \end{tabular}%
    }
\end{table*}

\begin{table*}[t]
    \centering
    \caption{Results on the English (EN) and Chinese (CN) subsets of GEdit-Bench. We evaluate all models using the official benchmark protocol. Overall combines semantic consistency (SC) and perceptual quality (PQ). Higher is better for all metrics. Bold indicates the unique best result within each backbone group.}
    \label{tab:gedit_main}
    \small
    \setlength{\tabcolsep}{4pt}
    \renewcommand{\arraystretch}{1.12}
    \begin{tabular*}{\textwidth}{@{\extracolsep{\fill}}l*{6}{c}@{}}
        \toprule
        & \multicolumn{3}{c}{GEdit-Bench-EN}
        & \multicolumn{3}{c}{GEdit-Bench-CN} \\
        \cmidrule(lr){2-4}\cmidrule(lr){5-7}
        Model / Method & SC & PQ & Overall & SC & PQ & Overall \\
        \midrule
GPT-Image-2~\cite{gptimage2} & 9.346 & 8.392 & 8.713 & 9.392 & 8.404 & 8.758 \\
Nano-Banana-2~\cite{nanobanana2} & 9.124 & 8.272 & 8.548 & 9.163 & 8.339 & 8.615 \\
Qwen-Image-2.1~\cite{qwenimage21} & 8.952 & 8.063 & 8.259 & 8.654 & 8.076 & 8.032 \\
HunyuanImage-3.0-Instruct~\cite{hunyuanimage30instruct} & 9.068 & 8.134 & 8.367 & 9.094 & 8.122 & 8.370 \\
\midrule
\multicolumn{7}{@{}l@{}}{\textit{FLUX.2-klein-9B}} \\
\quad Base & 8.281 & 7.922 & 7.719 & 8.310 & 7.952 & 7.775 \\
\quad + Flow-GRPO & 8.373 & 7.955 & 7.858 & \textbf{8.454} & \textbf{7.992} & \textbf{7.922} \\
\quad + C2C (ours) & \textbf{8.403} & \textbf{7.969} & \textbf{7.864} & 8.426 & 7.962 & 7.895 \\
\midrule
\multicolumn{7}{@{}l@{}}{\textit{Qwen-Image-Edit-2511}} \\
\quad Base & 8.969 & \textbf{8.063} & 8.339 & 8.951 & 8.030 & 8.320 \\
\quad + Flow-GRPO & 8.997 & 8.033 & 8.339 & 8.939 & \textbf{8.078} & \textbf{8.334} \\
\quad + C2C (ours) & \textbf{9.013} & 8.002 & 8.327 & \textbf{8.980} & 7.982 & 8.300 \\
        \bottomrule
    \end{tabular*}
\end{table*}

\paragraph{Training configuration.}
Both backbones are optimized with Flow-GRPO for 400 training steps using
LoRA~\cite{lora} with rank 64 and $\alpha_{\mathrm{LoRA}}=128$.
Each rollout batch contains 48 editing instructions, with 16 candidate
results generated per instruction.
We use 12 sampling steps, including three SDE steps within the first
half of the sampling schedule, with an SDE noise parameter
$\eta_{\mathrm{SDE}}=0.7$.
The learning rates are $2\times10^{-4}$ for Qwen-Image-Edit-2511 and
$1\times10^{-4}$ for FLUX.2-klein-9B, with linear warmup over the
first 20 training steps.
The surrogate clipping range is fixed at
$\epsilon_{\mathrm{clip}}=10^{-4}$ throughout training.
For defect map construction, we select the top $k=4$ attention layers
for each defect token and image, then clip the smoothed responses to
$[0.01,0.02]$ and linearly rescale them to $[0,1]$.
For the defect-aware patch objective, we set $\tau=0.1$ and adopt a
two-stage schedule with $\rho=0$ for the first 240 training steps
(60\%) and $\rho=0.5$ for the remaining 160 steps (40\%), with a
detailed schedule and strength analysis in Section~\ref{sec:rho_ablation}.
The global Flow-GRPO objective remains active throughout training,
and the patch objective is introduced in the second stage.

\begin{figure*}[t]
    \centering
    \includegraphics[width=\textwidth]{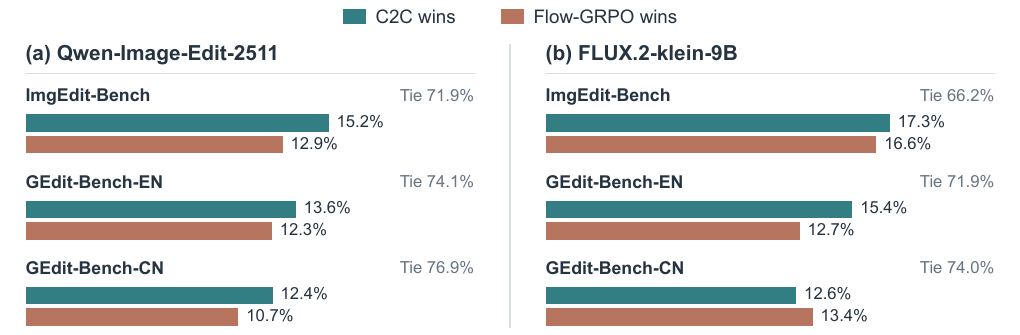}
    \caption{\textbf{Pairwise comparison of C2C and Flow-GRPO.}
    Results for (a) Qwen-Image-Edit-2511 and (b) FLUX.2-klein-9B across
    ImgEdit-Bench and GEdit-Bench (EN/CN). Bars indicate win rates for
    C2C and Flow-GRPO, with tie rates shown beside each benchmark label.}
    \label{fig:pairwise_comparison}
\end{figure*}

\subsection{Main Results}

Tables~\ref{tab:imgedit_main} and~\ref{tab:gedit_main} compare C2C with the pretrained editors and standard Flow-GRPO.
On ImgEdit-Bench, C2C improves the overall score over Flow-GRPO from 4.01 to 4.05 for FLUX.2-klein-9B and from 4.37 to 4.38 for Qwen-Image-Edit-2511.
On GEdit-Bench-EN, C2C improves semantic consistency on both backbones. It also improves perceptual quality and overall scores for FLUX, while both scores decrease slightly for Qwen.
These gains are incremental, consistent with the relatively modest changes in editing behavior observed under both RL variants.

On GEdit-Bench-CN, C2C yields slightly lower overall and perceptual quality scores on both backbones, with mixed changes in semantic consistency.
This pattern is consistent with a shift in the balance between global image-level optimization and local defect correction. The additional spatial objective reinforces defect-focused updates on English training examples, which may favor the training distribution and limit how well these refinements transfer to Chinese instructions.
The gains on ImgEdit-Bench and in semantic consistency on GEdit-Bench-EN show that adding defect-aware spatial feedback to Flow-GRPO benefits both backbones.

\begin{figure*}[t]
    \centering
    \includegraphics[width=\textwidth]{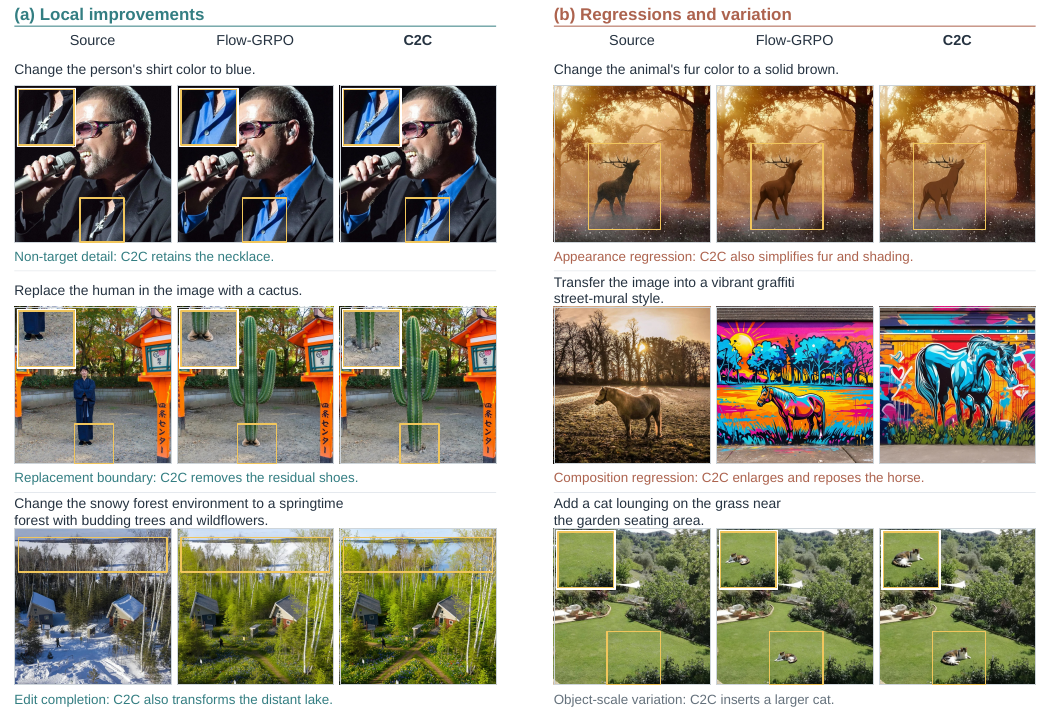}
    \caption{\textbf{Qualitative comparison of Flow-GRPO and C2C.}
    Visualizations are shown for Qwen-Image-Edit-2511:
    (a) C2C better preserves local details and completes edits in these examples.
    (b) Other examples show regressions in texture, composition, and object scale,
    including an oversized cat.}
    \label{fig:qualitative-comparison}
\end{figure*}

\begin{figure*}[t]
    \centering
    \includegraphics[width=\textwidth]{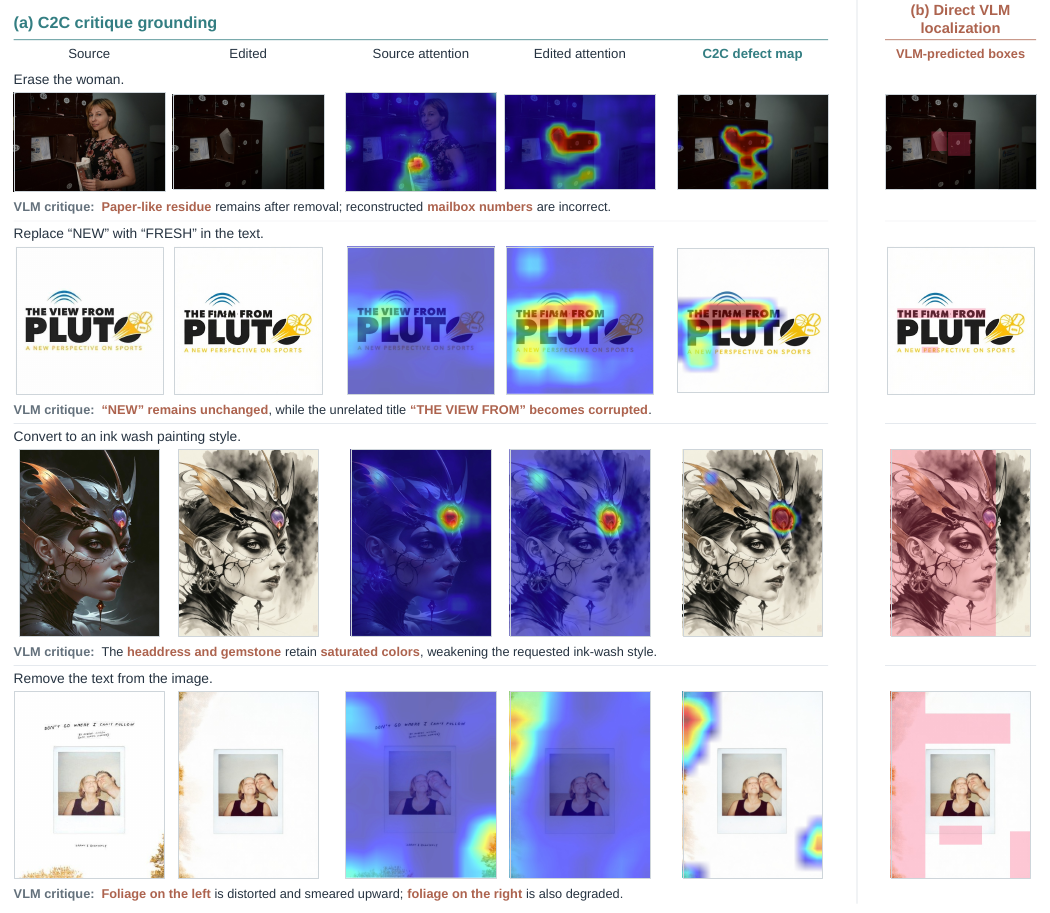}
    \caption{\textbf{Qualitative comparison of defect localization.}
    (a) C2C combines attention over the source and edited images into a defect map.
    (b) The same VLM judge directly predicts bounding boxes.}
    \label{fig:defect_map_qualitative}
\end{figure*}

\subsection{Pairwise Evaluation}
Tables~\ref{tab:imgedit_main} and~\ref{tab:gedit_main} summarize overall performance but offer limited insight into the specific changes introduced by C2C.
The conservative policy updates used to stabilize RL training largely preserve each backbone's editing characteristics, making the differences between Flow-GRPO and C2C subtler than those between different pretrained editors.
To examine whether C2C improves the local details it targets, we directly compare C2C and Flow-GRPO within each backbone using Gemini-3.1-Pro~\cite{gemini31}.
Each comparison uses outputs for the same source image and instruction and is performed twice with the presentation order reversed.
We record a win only when the same method is preferred in both evaluations, reducing sensitivity to presentation order and inconsistent judgments.

Figure~\ref{fig:pairwise_comparison} shows that C2C obtains more wins than Flow-GRPO in five of the six evaluation settings.
For Qwen-Image-Edit-2511, C2C is preferred more frequently on all three evaluation sets, including 15.2\% versus 12.9\% on ImgEdit-Bench.
For FLUX, C2C also leads on ImgEdit-Bench and GEdit-Bench-EN, reaching 15.4\% versus 12.7\% on the latter, while Flow-GRPO retains a slight advantage on GEdit-Bench-CN.
Most comparisons remain tied under this conservative protocol, with tie rates ranging from 66.2\% to 76.9\%.
The preference margins are modest but favor C2C in most settings, providing complementary evidence of improvements beyond the aggregate benchmark scores.

Figure~\ref{fig:qualitative-comparison} further illustrates how these preferences arise on Qwen-Image-Edit-2511 by comparing C2C directly against Flow-GRPO.
In Figure~\ref{fig:qualitative-comparison}(a), corresponding to cases where C2C is preferred, it preserves local details and completes edits more thoroughly: during shirt recoloring, C2C retains the necklace inadvertently removed by Flow-GRPO; when replacing a person with a cactus, it removes residual shoes; and in the seasonal transformation, it updates the distant lake more completely.
Conversely, cases where Flow-GRPO wins reflect occasional regressions under C2C, as shown in Figure~\ref{fig:qualitative-comparison}(b), including simplified fur texture and shading in the deer example, altered subject scale and pose in the horse example, and a disproportionately large cat in the object-insertion example.
These cases expose remaining challenges in controlling edit magnitude and maintaining global fidelity.
Taken together, the pairwise comparisons and qualitative examples indicate that C2C improves local editing quality over Flow-GRPO in many cases, particularly for detail preservation, artifact removal, and localized edit completion, while still exhibiting occasional over-editing.

\begin{table}[t]
    \centering
    \caption{Ablation of spatial correction strength and scheduling
    on ImgEdit-Bench using Qwen-Image-Edit-2511.
    The two-stage schedule uses $\rho=0$ for the first 60\% of training
    and $\rho=0.5$ for the remaining 40\%.
    Higher is better; the best result is bold.}
    \label{tab:rho_ablation}
    \small
    \setlength{\tabcolsep}{4pt}
    \renewcommand{\arraystretch}{1.10}
    \begin{tabular*}{\linewidth}{@{\extracolsep{\fill}}llc@{}}
        \toprule
        Schedule & $\rho$ & ImgEdit Overall \\
        \midrule
        Fixed & $0$ & 4.37 \\
        Fixed & $0.25$ & 4.33 \\
        Fixed & $0.5$ & 4.35 \\
        Fixed & $1$ & 4.28 \\
        \midrule
        Two-stage & $0\!\rightarrow\!0.5$ & \textbf{4.38} \\
        \bottomrule
    \end{tabular*}
\end{table}

\subsection{Qualitative Analysis of Defect Maps}
Figure~\ref{fig:defect_map_qualitative} shows a clear correspondence between the judge's textual critiques and their associated visual attention.
The responses highlight evidence relevant to the diagnosed failures, including corrupted text and residual colors inconsistent with the requested ink-wash style.
These qualitative examples support our design choice of fusing attention over both the source and edited images: relying on a single branch alone risks missing certain defect cues.
In the text-removal example, source attention highlights the foliage on the right, while edited attention emphasizes the distorted foliage on the left, and combining the two captures both regions.
Filtering anomalous responses and fusing both branches yields more coherent defect maps with fewer background distractions.

The final two columns compare C2C defect maps with bounding boxes predicted directly by the same VLM judge. Both use the same image pair, editing instruction, and defect assessment prompt, with an additional request for box coordinates in the direct prediction setting.
Methods such as SpatialFlow-GRPO~\cite{spatialflowgrpo} obtain box-based feedback through dedicated spatial training. Here, we examine what the existing judge can localize without additional training.
In the ink-wash example, the predicted box covers much of the portrait, while the C2C map responds most strongly to the residual color around the gemstone.
In the text-removal example, several boxes extend into clean background regions, while the defect map more closely follows the affected foliage.
These examples show how critique grounding can recover focused spatial feedback from the judge's existing attention without additional localization training.

\subsection{Effect of Spatial Correction Strength}
\label{sec:rho_ablation}
Table~\ref{tab:rho_ablation} examines the strength and timing of spatial correction for Qwen-Image-Edit-2511 on ImgEdit-Bench.
At a fixed $\rho=1$, the overall score drops from 4.37 for the global-only baseline ($\rho=0$) to 4.28.
We observe inconsistent lighting and poor blending in some outputs at $\rho=1$, suggesting that overly strong spatial correction can disrupt global visual coherence.
By contrast, the two-stage schedule first optimizes the global objective and then introduces local defect correction while continuing global optimization, reaching 4.38 compared with 4.37 for $\rho=0$ and 4.35 for fixed $\rho=0.5$.

\section{Conclusion}
\label{sec:conclusion}

We introduced \textbf{C2C} (Critique-to-Credit), which grounds diagnostic VLM critiques via self-attention over source and edited images into spatial defect maps to guide reinforcement learning for image editing. By repurposing existing judge attention and combining it with a decoupled patch-level objective—without external masks, detectors, or spatial evaluators—C2C concentrates negative credit on defective regions while mitigating over-suppression elsewhere. Across two editing backbones, it improves ImgEdit-Bench overall scores, GEdit-Bench-EN semantic consistency, and pairwise win rates over Flow-GRPO, particularly in preserving fine details and completing localized edits. Meanwhile, controlling edit magnitude, preventing occasional over-editing, and improving cross-lingual transfer remain open challenges for future work.
{
    \small
    \bibliographystyle{ieeenat_fullname}
    \bibliography{main}
}


\end{document}